\documentclass[10pt,twocolumn]{article}
\usepackage[letterpaper,margin=0.75in,columnsep=0.25in]{geometry}
\usepackage[T1]{fontenc}
\usepackage{times}
\usepackage{amsmath,amssymb}
\usepackage{graphicx}
\usepackage{booktabs}
\usepackage{url}
\usepackage[hidelinks]{hyperref}
\usepackage[round]{natbib}
\usepackage{caption}
\usepackage{graphicx}
\usepackage{placeins}
\usepackage{dblfloatfix}
\title{NeuroMDD: Frontal EEG Biomarker Discovery and
Cross-Dataset Replication for Major Depressive Disorder}

\author{
Rashmi Thimmaraju \\
Long Island University ,USA\\
\texttt{rashmi.lnu@my.liu.edu}
\and
Abla Bedoui, Ph.D. \\
Long Island University ,USA\\
\texttt{Abla.Bedoui@liu.edu}
}

\date{}

\begin{document}
\maketitle

\begin{abstract}
Major depressive disorder (MDD) is a prevalent psychiatric condition for which reliable and reproducible neurophysiological biomarkers remain difficult to establish. Electroencephalography (EEG) provides a noninvasive approach to investigating depression-related neural activity, yet variability across datasets, recording protocols, and analytical methods complicates biomarker identification and clinical translation. We present NeuroMDD, a frontal EEG biomarker discovery and cross-dataset replication study that integrates statistical association testing, temporal stability assessment, independent external replication, and permutation-validated machine learning. The framework analyzes 58 EEG features extracted from three frontal electrodes (Fp1, Fpz, and Fp2) in the MODMA dataset, comprising 54 participants (26 with MDD and 28 healthy controls). Seven EEG biomarkers survive Benjamini-Hochberg false discovery rate correction, with elevated frontal beta-band power observed in participants with MDD. To assess cross-dataset reproducibility, we examine an independent NEMAR cohort of 56 participants (29 with MDD and 27 healthy controls), where frontal beta-power associations at Fp1 and Fp2 replicate in direction and remain significant after multiple-comparison correction. We further evaluate individual-level predictive performance using logistic regression with all 58 EEG features under repeated nested cross-validation and 1,000 participant-label permutations. The classifier achieves a mean balanced accuracy of 58.2\% ($p=0.0949$), which does not reach statistical significance, while the secondary mean ROC AUC reaches 0.6272 ($p=0.0490$). These findings demonstrate that reproducible frontal EEG associations can be identified across independent depression cohorts, while highlighting the distinction between statistically replicated biomarkers and reliable individual-level diagnostic prediction. NeuroMDD provides an evidence-driven framework for evaluating EEG biomarkers through independent replication and rigorous statistical validation.
\end{abstract}


\section{Introduction}
\label{sec:introduction}

Major depressive disorder (MDD) is a complex psychiatric condition associated with substantial impairments in emotional, cognitive, and behavioral functioning. Despite advances in psychiatric research, the identification of reliable neurophysiological biomarkers for depression remains an important challenge. Clinical assessment continues to rely primarily on symptom-based evaluation, while objective measures capable of characterizing depression-related neural activity have not yet achieved sufficient reproducibility for routine diagnostic use. This motivates the investigation of accessible neurophysiological measurements that can support a more systematic understanding of MDD.
Electroencephalography (EEG) provides a noninvasive and comparatively accessible method for measuring brain electrical activity with high temporal resolution. Prior research has investigated spectral power, hemispheric asymmetry, signal complexity, and other EEG-derived characteristics as potential correlates of depression. Frontal EEG activity is of particular interest because frontal neural systems are implicated in emotional regulation and cognitive control. However, reported EEG associations vary across studies, and differences in participant characteristics, recording protocols, preprocessing procedures, and statistical methodology complicate comparisons between datasets.
A central challenge in EEG-based depression research is distinguishing statistically significant group-level differences from reproducible biomarkers and reliable individual-level prediction. A feature that differs between participants with MDD and healthy controls in one dataset may not exhibit the same association in an independent cohort. Similarly, statistically significant biomarkers do not necessarily provide sufficient predictive information for accurate classification of previously unseen individuals. Small sample sizes, high-dimensional feature spaces, multiple comparisons, and model-selection bias can further inflate apparent performance when evaluation procedures are not carefully controlled.
We present \textbf{NeuroMDD}, a study of frontal EEG biomarker discovery, temporal stability, cross-dataset replication, and permutation-validated machine learning for major depressive disorder. Our investigation begins with the MODMA dataset, comprising 54 participants, including 26 individuals with MDD and 28 healthy controls. We examine 58 EEG-derived features from three frontal electrodes (Fp1, Fpz, and Fp2) and apply multiple-comparison correction to identify depression-associated biomarkers. We additionally examine temporal stability evidence to characterize the consistency of selected EEG measurements across recording segments.
To evaluate external reproducibility, we investigate frontal beta-band power associations in an independent NEMAR cohort containing 56 participants, including 29 individuals with MDD and 27 healthy controls. This analysis assesses whether the direction and statistical significance of selected associations are preserved across independent datasets. We then investigate individual-level discrimination using a logistic regression classifier evaluated with repeated nested cross-validation and participant-label permutation testing. Importantly, external biomarker replication and machine-learning classification are treated as distinct evaluation objectives.
Our analysis identifies seven MODMA EEG features that survive Benjamini-Hochberg false discovery rate correction. Frontal beta-band power is elevated in the MDD group, and associations at Fp1 and Fp2 replicate in the independent NEMAR cohort after multiple-testing correction. In contrast, the primary all-feature logistic regression classifier achieves a mean balanced accuracy of 0.5820 with an empirical permutation $p$-value of 0.0949, providing insufficient evidence to reject the primary null hypothesis. A secondary ROC AUC of 0.6272 yields a nominal permutation $p$-value of 0.0490. These results emphasize the importance of interpreting reproducible group-level associations separately from individual-level diagnostic performance.
The principal contributions of this work are summarized as follows:

\begin{itemize}
\item \textbf{Frontal EEG biomarker discovery:}
We examine 58 EEG-derived features in the MODMA cohort and identify seven depression-associated biomarkers after false discovery rate correction.

\item \textbf{Temporal stability assessment:}
We incorporate EEG stability analyses to investigate the consistency of selected biomarker measurements across recording segments.

\item \textbf{Independent cross-dataset replication:}
We evaluate frontal beta-power associations in an independent NEMAR cohort and identify directionally consistent, multiple-testing-corrected associations at Fp1 and Fp2.

\item \textbf{Permutation-validated machine learning:}
We assess individual-level classification using repeated nested cross-validation and 1,000 participant-label permutations, distinguishing primary and secondary evaluation outcomes.

\item \textbf{Evidence-based interpretation:}
We demonstrate why replicated EEG associations should not be interpreted as evidence of clinically reliable individual-level diagnosis without corresponding predictive validation.
\end{itemize}
The remainder of this paper is organized as follows. Section~\ref{sec:related_work} reviews prior research on EEG biomarkers and depression classification. Subsequent sections describe the datasets, feature extraction, statistical analyses, external replication protocol, and machine-learning evaluation. We then present the results, discuss their implications, identify methodological limitations, and conclude with directions for future research.


\section{Related Work}
\label{sec:related_work}

\subsection{EEG Biomarkers of Major Depressive Disorder}

Electroencephalography (EEG) has been
investigated as a potential source of
neurophysiological biomarkers for major
depressive disorder (MDD). Its noninvasive
nature, high temporal resolution, and
comparatively low acquisition cost make
it attractive for examining
depression-associated neural activity.
Previous studies have investigated
frequency-domain power, frontal asymmetry,
and other EEG-derived characteristics
in relation to depression
\cite{newson2019eeg,allen2004asymmetry,
mumtaz2017eeg}.
EEG-based approaches have also been
developed for automated depression
screening and classification
\cite{acharya2018depression,
shi2020depression}.
However, findings across EEG studies
must be interpreted in light of
differences in clinical populations,
recording configurations, preprocessing
procedures, and analytical methods.
Methodological assumptions can affect
the interpretation of frontal EEG
measurements
\cite{allen2004asymmetry}.
These considerations motivate
evaluation frameworks that distinguish
initial biomarker discovery from
independent replication and
individual-level predictive validation.


\subsection{Frontal EEG Activity and Spectral Biomarkers}
Frontal EEG measurements have received
considerable attention in depression research
because frontal neural systems are involved
in affective processing, cognitive control,
and emotion regulation
\cite{allen2004asymmetry,allen2004stability}.
Previous studies have investigated
frequency-specific activity across delta,
theta, alpha, beta, and gamma bands,
as well as hemispheric differences in
frontal electrophysiological activity
\cite{newson2019eeg}.
Frontal alpha asymmetry has historically
been investigated as a potential correlate
of affective functioning and depressive
symptoms. However, methodological assumptions,
including reference selection and
signal-processing procedures, can influence
the interpretation of frontal EEG asymmetry
\cite{allen2004asymmetry}.
The temporal stability of frontal EEG
asymmetry has also been examined in
depression research
\cite{allen2004stability}.
Nevertheless, temporal measurement
consistency and the ability to
distinguish clinical groups represent
different scientific objectives.
Other spectral characteristics,
including beta-band activity, have
also been investigated in relation
to psychiatric conditions. Reported
spectral associations may vary across
clinical populations, recording
conditions, and analytical procedures
\cite{newson2019eeg}.
Spectral power measurements are influenced
by acquisition and processing decisions,
including reference selection, filtering,
artifact rejection, frequency-band
definitions, and normalization procedures.
Consequently, statistically significant
spectral differences identified in one
cohort cannot automatically be assumed
to generalize to independently acquired
EEG recordings
\cite{allen2004asymmetry,newson2019eeg}.
NeuroMDD investigates spectral and
other EEG-derived features from the
frontal electrodes Fp1, Fpz, and Fp2
using the MODMA dataset
\cite{cai2020modma,shi2020depression}.
Rather than assuming a universal
direction of depression-associated
spectral changes, the study evaluates
observed group differences in MODMA
and examines whether selected
beta-power associations reproduce
in an independent NEMAR cohort
\cite{mumtaz2026nemar}.


\subsection{EEG Feature Engineering and Statistical Biomarker Discovery}

EEG-based depression studies have
investigated conventional spectral
features alongside nonlinear and
complexity-based measurements
\cite{mumtaz2017eeg,acharya2018depression}.
Power spectral density and band-power
features characterize the distribution
of signal energy across frequency
ranges, whereas entropy, complexity,
and nonlinear dynamical measures
aim to capture additional properties
of electrophysiological time series.
These complementary feature families
can provide different descriptions
of neural activity. However,
evaluating numerous candidate
features introduces a
multiple-testing problem.
Even when no true association
exists, some features may appear
statistically significant by chance
when many hypotheses are tested
simultaneously.
False discovery rate (FDR)
procedures, including the
Benjamini-Hochberg method,
provide a framework for controlling
the expected proportion of false
discoveries among rejected hypotheses
under their applicable assumptions
\cite{benjamini1995controlling}.
In EEG biomarker research,
multiple-comparison correction is
particularly important when
statistical analyses examine
many electrodes, frequency bands,
or nonlinear features.
NeuroMDD evaluates 58 frontal EEG
features and applies the
Benjamini-Hochberg FDR correction
to the MODMA group-association
analyses.
This approach prioritizes
multiple-comparison-adjusted
statistical evidence rather than
interpreting unadjusted
significance alone.
Importantly, FDR correction
addresses multiplicity but does
not eliminate potential demographic,
clinical, or methodological
confounding. Accordingly, the
statistical discovery findings
are interpreted alongside
covariate-adjusted sensitivity
analyses and independent
association-level replication.


\subsection{Cross-Dataset Reproducibility of EEG Biomarkers}
Independent replication is an important
requirement for evaluating the robustness
of candidate neurophysiological biomarkers.
An EEG association identified within a
single dataset may reflect characteristics
of the original cohort, recording equipment,
preprocessing pipeline, or sampling
variability rather than a reproducible
association with the clinical condition.
Previous EEG-based depression studies have
investigated spectral characteristics,
nonlinear features, and machine-learning
approaches using different recording
configurations and analytical methodologies
\cite{mumtaz2017eeg,acharya2018depression,
shi2020depression}.
Cross-dataset analysis introduces
additional challenges because EEG
datasets may differ in electrode
availability, sampling frequency,
recording duration, reference
configuration, participant demographics,
and artifact characteristics.
Such differences can influence feature
distributions and complicate direct
comparisons of statistical associations
across independently acquired datasets
\cite{allen2004asymmetry,newson2019eeg}.
Replication studies must therefore
distinguish between reproducing the
direction of a group-level association,
reproducing statistical significance,
and demonstrating successful transfer
of an individual-level prediction model.
These are related but scientifically
distinct objectives and should not
be interpreted interchangeably.
NeuroMDD addresses this distinction
by evaluating selected frontal
beta-power associations initially
identified in the MODMA dataset
\cite{cai2020modma}
using an independent EEG cohort
available through NEMAR
\cite{mumtaz2026nemar}.
The external analysis examines whether
the direction and multiple-comparison-
adjusted statistical evidence for
selected frontal beta-power associations
reproduce across the two datasets.
This constitutes association-level
replication rather than independent
validation of the MODMA-trained
classification model.
Consequently, the findings are
interpreted as evidence concerning
the reproducibility of selected
group-level EEG associations, not
as proof of clinical diagnostic
utility or generalizable
individual-level prediction.


\subsection{Machine Learning for EEG-Based Depression Classification}

Machine-learning approaches have been
widely investigated for classifying
major depressive disorder (MDD) using
electroencephalographic features.
Previous studies have explored
conventional machine-learning
techniques and deep neural networks
to identify multivariate patterns
that distinguish individuals with MDD
from healthy controls
\cite{mumtaz2017eeg,acharya2018depression,
shi2020depression}.
However, EEG-based classification
studies face methodological challenges
associated with limited sample sizes,
high-dimensional feature representations,
hyperparameter selection, and potential
information leakage.
In particular, performing data-dependent
feature selection or estimating
preprocessing parameters using the
complete dataset before cross-validation
can introduce information from held-out
participants into model development,
potentially producing optimistic
performance estimates
\cite{varma2006bias}.
Nested cross-validation provides
a framework for separating
hyperparameter optimization from
outer-fold performance evaluation.
By performing model selection within
the training portion of each outer fold,
nested cross-validation can reduce
selection-related bias in estimated
predictive performance
\cite{varma2006bias}.
Participant-level data partitioning
is also important when multiple
observations originate from the
same individual. Measurements from
a given participant should not
appear in both training and test
partitions within the same fold,
as this can compromise the
independence of evaluation samples.
Permutation testing provides an
additional statistical framework
for evaluating whether observed
classification performance exceeds
what would be expected under a
specified label-exchangeability
null hypothesis
\cite{ojala2010permutation}.
When hyperparameter optimization
forms part of the model evaluation
procedure, repeating the complete
model-selection workflow within
each permutation helps account
for the flexibility introduced
by the optimization process.
NeuroMDD uses repeated nested
cross-validation and participant-label
permutation testing to evaluate
an L2-regularized logistic regression
classifier based on the complete
58-feature MODMA representation.
The implementation uses the
scikit-learn machine-learning
framework
\cite{pedregosa2011scikit}.
The analysis distinguishes its
prespecified primary balanced-accuracy
outcome from secondary ROC AUC results.
Importantly, the primary classification
experiment did not demonstrate
statistically significant performance
above the permutation null
(mean balanced accuracy = 0.5820,
empirical $p=0.0949$).
Accordingly, the observed
classification results are
interpreted as exploratory evidence
rather than proof of established
diagnostic utility or
generalizable individual-level
prediction.

\subsection{Research Gap and Positioning of NeuroMDD}
Previous EEG-based depression research
has investigated a broad range of
candidate neurophysiological biomarkers,
including spectral power, frontal
asymmetry, and nonlinear EEG
characteristics
\cite{allen2004asymmetry,
newson2019eeg,mumtaz2017eeg}.
Machine-learning approaches have
also been developed to identify
multivariate EEG patterns associated
with major depressive disorder
\cite{acharya2018depression,
shi2020depression}.
Although these studies provide
important foundations, statistical
association, temporal measurement
stability, independent replication,
and individual-level predictive
validity represent distinct
dimensions of biomarker evidence.
Demonstrating a statistically
significant group-level association
does not necessarily establish
measurement reliability,
cross-dataset reproducibility,
or clinically meaningful
classification performance.
Similarly, temporal measurement
consistency within a recording
does not independently establish
longitudinal test-retest reliability
or diagnostic validity
\cite{allen2004stability,
mcgraw1996icc}.
NeuroMDD addresses these
methodological distinctions by
integrating four complementary
analytical components.
First, the study evaluates
58 frontal EEG features in
the MODMA dataset using
Benjamini-Hochberg false
discovery rate correction
\cite{cai2020modma,
benjamini1995controlling}.
Second, within-recording
temporal stability is assessed
using intraclass correlation
coefficients calculated across
early, middle, and late recording segments \cite{mcgraw1996icc}.
Third, selected frontal
beta-power associations
are examined for independent
association-level replication
in the NEMAR dataset
\cite{mumtaz2026nemar}.
Fourth, individual-level
classification is evaluated
using repeated nested
cross-validation and
participant-label permutation
testing
\cite{varma2006bias,
ojala2010permutation}.
The principal objective of
NeuroMDD is not to establish
a clinically deployable
diagnostic system.
Instead, the study evaluates
the strength and limitations
of evidence supporting
frontal EEG biomarkers
of major depressive disorder.
By separating statistical
discovery, within-recording
measurement stability,
independent association
replication, and predictive
evaluation, NeuroMDD aims
to provide a transparent
and reproducibility-oriented
framework for interpreting
EEG biomarker findings.


\section{Methodology}
\label{sec:methodology}

\subsection{Implemented System}
NeuroMDD is an EEG-based research framework designed to investigate neurophysiological biomarkers of major depressive disorder (MDD) through statistical discovery, temporal stability assessment, independent cross-dataset replication, and permutation-validated machine learning. The implemented system follows a multi-stage analytical workflow:
\begin{quote}\itshape
MODMA EEG $\rightarrow$ EEG Preprocessing
$\rightarrow$ 58-Feature Extraction
$\rightarrow$
\{Biomarker Discovery, Temporal Stability,
ML Classification\}

\medskip
Selected Frontal Beta Biomarkers
$\rightarrow$ Independent NEMAR Replication
$\rightarrow$ Cross-Dataset Evidence
\end{quote}
The study uses MODMA as the primary discovery 
and machine-learning dataset and NEMAR 
as an independent cohort for 
association-level replication. 
The replication analysis does not evaluate 
a MODMA-trained classifier on NEMAR. 
Instead, it examines whether selected 
frontal beta-power associations reproduce 
in an independently acquired dataset.

The implemented research framework comprises six components:

\begin{enumerate}
\item \textbf{EEG Preprocessing.}
The MODMA discovery cohort comprised 54 participants,
including 26 individuals with major depressive disorder
(MDD) and 28 healthy controls (HC). Resting-state EEG
recordings from three frontal channels were analyzed
at a sampling frequency of 250~Hz.
The raw EEG signals were decoded from their stored
integer representation and converted to floating-point
values. Channel-wise median subtraction was applied
to remove constant offsets. A 50~Hz notch filter
(quality factor $Q=30$) was used to suppress
power-line interference, followed by fourth-order
Butterworth high-pass and low-pass filters with cutoff
frequencies of 1~Hz and 45~Hz, respectively.
Forward-backward filtering was applied to avoid
phase distortion.
The preprocessed recordings were divided into
non-overlapping 10-second epochs (2,500 samples per
epoch). Incomplete trailing segments were discarded.
The analysis used a previously established
epoch-quality-control mask, which identified
6,509 retained epochs and 179 rejected epochs
across the 54 participants.
EEG-derived features were computed from the retained
epochs and aggregated using the median across epochs
for each participant. The resulting participant-level
dataset contained 58 features per participant and
was used for subsequent biomarker discovery and
machine-learning evaluation.

\item \textbf{EEG Feature Extraction.}
A total of 58 EEG-derived features were extracted
to characterize spectral activity, signal complexity,
frontal asymmetry, and functional connectivity.
Features were calculated from retained EEG epochs
and summarized at the participant level using
median aggregation.

\textbf{Feature Definitions and Channel Mapping.}
The MODMA dataset documentation specifies that the three
EEG data columns correspond to Fp1, Fpz, and Fp2,
respectively. Accordingly, Ch0 denotes Fp1 (left frontal),
Ch1 denotes Fpz (midline frontal), and Ch2 denotes Fp2
(right frontal).
A total of 58 EEG-derived features were included in the
participant-level biomarker matrix. These consisted of
39 spectral features, 12 complexity features, three
frontal asymmetry features, one Pearson connectivity
feature, and three spectral coherence features.

The 39 spectral features comprised the following 13
measurements calculated separately for Ch0, Ch1, and Ch2:
\texttt{rel\_delta},
\texttt{rel\_theta},
\texttt{rel\_alpha},
\texttt{rel\_beta},
\texttt{log10\_total\_power\_1\_40},
\texttt{log10\_abs\_delta},
\texttt{log10\_abs\_theta},
\texttt{log10\_abs\_alpha},
\texttt{log10\_abs\_beta},
\texttt{alpha\_peak\_hz},
\texttt{alpha\_peak\_prominence\_db},
\texttt{spectral\_centroid\_hz}, and
\texttt{spectral\_entropy}.

The 12 complexity features comprised four measurements
calculated separately for Ch0, Ch1, and Ch2:
\texttt{renyi\_spectral\_entropy},
\texttt{sample\_entropy},
\texttt{permutation\_entropy}, and
\texttt{higuchi\_fd}.

For each of these 17 channel-specific measurements,
the feature name was formed by appending
\texttt{\_Ch0}, \texttt{\_Ch1}, or \texttt{\_Ch2}
to the measurement name, yielding 51 distinct features.

The remaining seven features were:
\begin{itemize}
    \item \texttt{alpha\_asymmetry\_ln\_Fp2\_minus\_Fp1}
    \item \texttt{theta\_asymmetry\_ln\_Fp2\_minus\_Fp1}
    \item \texttt{beta\_asymmetry\_ln\_Fp2\_minus\_Fp1}
    \item \texttt{median\_fisher\_z\_Fp1\_Fp2}
    \item \texttt{alpha\_coherence\_Fp1\_Fp2}
    \item \texttt{theta\_coherence\_Fp1\_Fp2}
    \item \texttt{beta\_coherence\_Fp1\_Fp2}
\end{itemize}

All features were aggregated at the participant level
using the median across retained EEG epochs.
The resulting matrix contained one observation per
participant and 58 biomarker variables.

\item \textbf{Statistical Biomarker Discovery.}
The 58 candidate features are evaluated for associations with diagnostic group in MODMA. Multiple comparisons are addressed using Benjamini-Hochberg false discovery rate (BH-FDR) correction \citep{benjamini1995controlling}. Seven biomarkers survive correction, including frontal beta-band power features showing higher values in the MDD group.

\item \textbf{Temporal Stability Assessment.}
Within-recording temporal stability
was evaluated for all 58 EEG features
using the MODMA cohort of 54 participants.
Each participant's EEG recording was
divided into three approximately
equal-duration chronological segments:
early, middle, and late.
For each segment, EEG feature values
were summarized using the median
across quality-controlled
10-second epochs, requiring at least
30 retained epochs per segment.
Measurement consistency was quantified
using the two-way absolute-agreement,
single-measure intraclass correlation
coefficient, ICC(A,1).
The analysis included pooled
participant-level estimates and
diagnosis-stratified estimates.
This assessment measures temporal
consistency within a recording session
and does not establish longitudinal
test-retest reliability.

\item \textbf{Independent External Replication.}
Selected frontal beta-power associations are evaluated in the NEMAR cohort, containing 56 participants (29 MDD and 27 healthy controls). The external analysis focuses on Fp1 and Fp2, the electrodes available for the corresponding replication comparisons. Both associations reproduce the MODMA direction and survive multiple-testing correction in NEMAR.

\item \textbf{Machine-Learning Evaluation.}
Individual-level classification is evaluated using all 58 MODMA features and an L2-regularized logistic regression model. Standardization is performed within the training pipeline. The evaluation uses five-fold outer cross-validation repeated ten times, three-fold inner cross-validation for hyperparameter selection, and 1,000 participant-label permutations. Balanced accuracy is the primary outcome and ROC AUC is secondary. The observed mean balanced accuracy is 0.5820 ($p=0.0949$), while mean ROC AUC is 0.6272 ($p=0.0490$).

\end{enumerate}
\subsection{Architecture}

\begin{figure*}[t]
    \centering
    \includegraphics[
        width=0.98\textwidth,
        keepaspectratio
    ]{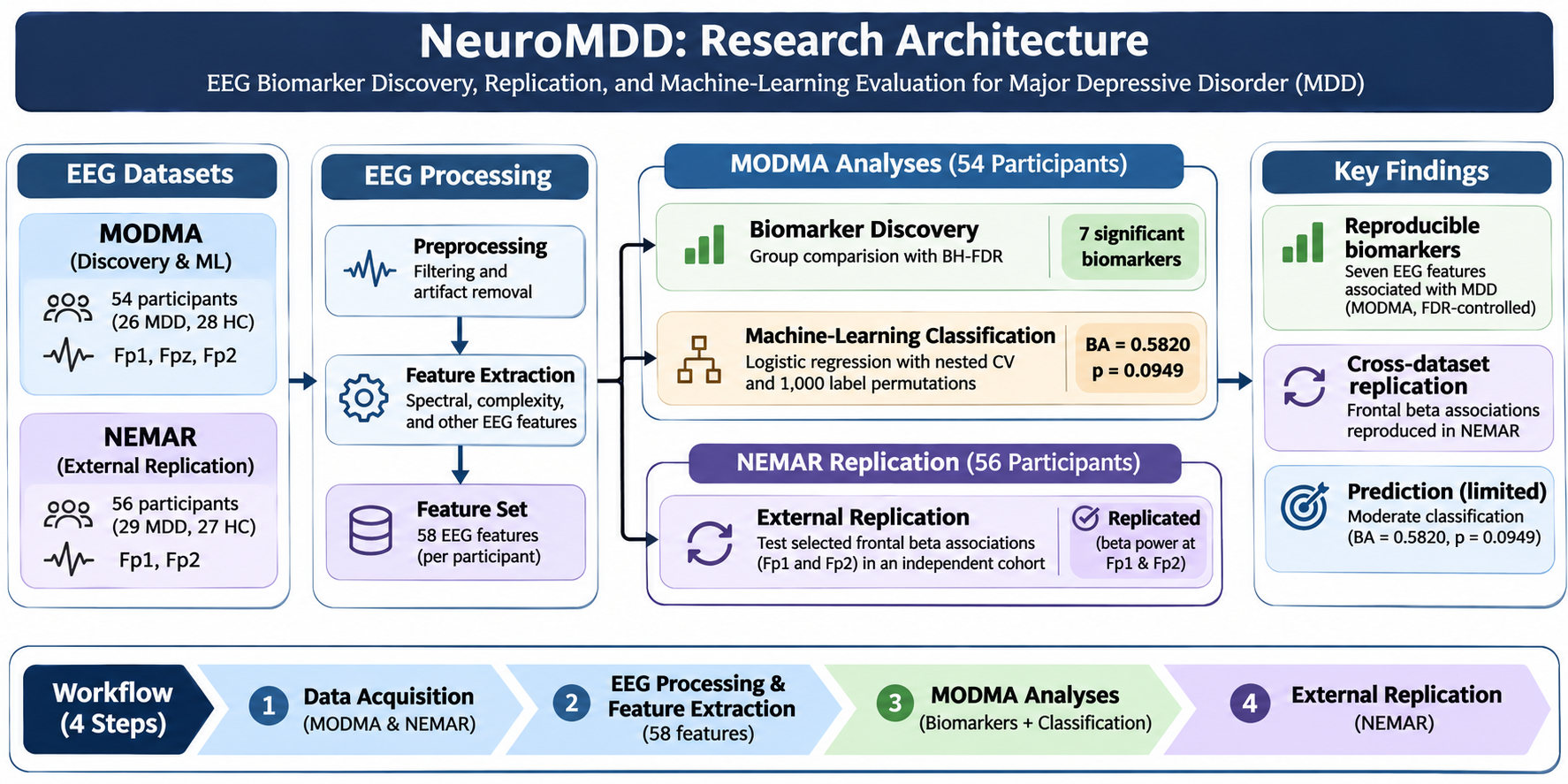}

    \caption{Overview of the NeuroMDD research
    architecture. MODMA frontal EEG recordings
    from 54 participants are processed to
    extract 58 EEG biomarkers. Statistical
    analysis identifies depression-associated
    features, while nested cross-validation
    and permutation testing evaluate
    individual-level classification.
    Selected frontal beta-power associations
    are independently examined in 56 NEMAR
    participants. The framework distinguishes
    biomarker reproducibility from predictive
    performance.}

    \label{fig:arch}
\end{figure*}

Figure~\ref{fig:arch} presents the NeuroMDD research architecture, distinguishing the primary MODMA analyses from independent NEMAR replication.

The workflow begins with MODMA frontal EEG recordings, followed by preprocessing and extraction of 58 participant-level biomarkers. These features support three analytical objectives: statistical biomarker discovery, temporal stability assessment, and individual-level classification.
The biomarker-discovery branch applies BH-FDR correction to identify depression-associated EEG features. Selected frontal beta-power associations are then evaluated independently in NEMAR to assess cross-dataset reproducibility. The classification branch uses repeated nested cross-validation and participant-label permutation testing to evaluate predictive evidence without treating the externally replicated biomarkers as proof of diagnostic accuracy.
The final evidence synthesis distinguishes statistically associated biomarkers, independently replicated associations, and individual-level prediction. This separation is central to the study because the primary classifier result does not reach statistical significance despite replication of selected frontal beta-power associations.

\begin{table*}[t]
    \centering
    \small
    \setlength{\tabcolsep}{8pt}
    \renewcommand{\arraystretch}{1.15}

    \begin{tabular}{lccc}
        \toprule
        Research Component &
        MODMA Discovery &
        MODMA ML &
        NEMAR Replication \\
        \midrule

        Participants &
        54 & 54 & 56 \\

        MDD / healthy controls &
        26 / 28 & 26 / 28 & 29 / 27 \\

        Frontal electrodes &
        Fp1, Fpz, Fp2 &
        Fp1, Fpz, Fp2 &
        Fp1, Fp2 \\

        Feature representation &
        58 features &
        58 features &
        Selected beta features \\

        BH-FDR association testing &
        Yes & No & Yes \\

        Temporal stability assessment &
        Yes & No & No \\

        Nested cross-validation &
        No & Yes & No \\

        Participant-label permutations &
        No & 1,000 & No \\

        External biomarker replication &
        No & No & Yes \\

        Independent classifier validation &
        No & No & No \\

        \bottomrule
    \end{tabular}

    \caption{Comparison of the NeuroMDD research
    components. MODMA supports statistical
    biomarker discovery, within-recording
    temporal stability analysis, and
    participant-level machine-learning
    evaluation. NEMAR provides independent
    association-level replication of selected
    frontal beta-power biomarkers.
    External classifier validation was
    not performed.}

    \label{tab:research_design}
\end{table*}

\section{Experimental Setup}
\label{sec:experimental_setup}

\subsubsection*{NEMAR Independent Replication Cohort}

The independent replication cohort was obtained from
the Mumtaz MDD Patients and Healthy Controls EEG
dataset, distributed through NEMAR under accession
\texttt{nm000114}, version \texttt{v1.0.0}.
Only eyes-closed resting-state EEG recordings
(\texttt{task-eyesClosed}) were considered.
The initial eligible dataset contained 58 recordings
(30 MDD and 28 HC) with available Fp1 and Fp2
channels. File-level SHA-256 checksums were used
to identify byte-identical recordings. For each
duplicate group, the recording with the
lexicographically first participant identifier
was retained. Two duplicate copies
(\texttt{sub-HS30} and \texttt{sub-MDDS34})
were excluded, resulting in 56 independent
recordings (29 MDD and 27 HC).
The external EEG recordings were processed at
their native sampling frequency of 256~Hz without
resampling. The Fp1 and Fp2 signals were read
from EDF files, converted to microvolt units,
and centered by subtracting the channel-wise
median. Fourth-order Butterworth high-pass
and low-pass filters with cutoff frequencies
of 1~Hz and 45~Hz were applied using
forward-backward zero-phase filtering.
No additional notch filter was applied.
Filtered recordings were segmented into
non-overlapping 10-second epochs containing
2,560 samples each. Incomplete trailing
segments were discarded.
Artifact quality control was performed
independently for each participant using
three epoch-level measurements: standard
deviation, peak-to-peak amplitude, and
maximum absolute first difference.
For each channel and measurement, robust
scores were calculated relative to the
participant-specific median and median
absolute deviation (MAD), scaled by 1.4826.
The maximum robust score across the two
channels and three measurements defined
the epoch-level artifact score. Epochs
with scores exceeding 25 were rejected.
Participants were required to retain at
least 10 complete epochs, corresponding
to 100 seconds of usable EEG.
The replication analysis focused on
participant-level absolute beta power at
Fp1 and Fp2. Fpz was unavailable in the
external electrode montage and was
therefore not included as an exact-electrode
replication target.
Because the discovery and replication
cohorts differed in acquisition and
signal-processing details, this analysis
was interpreted as harmonized independent
replication of frontal beta-power
associations, rather than exact
signal-processing replication or external
classifier validation.

\subsubsection*{Beta-Power Calculation and
Cross-Dataset Comparability}
Absolute beta-band power was evaluated in the
13-30~Hz frequency range in both the MODMA
discovery cohort and the independent NEMAR
replication cohort. Power spectral density
(PSD) was estimated using Welch's method
with a Hann window, constant detrending,
and density scaling. Absolute beta power
was calculated by trapezoidal integration
of the PSD over the half-open frequency
interval $13 \leq f < 30$~Hz.
For MODMA, PSD estimation was performed on
10-second epochs sampled at 250~Hz using
2,500-sample Welch segments without overlap.
For NEMAR, PSD estimation was performed on
10-second epochs sampled at 256~Hz using
512-sample Welch segments with 50\% overlap
and a 512-point FFT.
In both datasets, EEG processing and feature
extraction were conducted at the participant
level, and retained epochs were summarized
using median aggregation. The primary
replication variables were log-transformed
absolute beta-power measurements at the
corresponding frontal electrodes.
Fp1 and Fp2 were selected as the primary
replication targets because they were shared
by both datasets and because beta-power
associations at these electrodes were
identified in the MODMA discovery analysis.
The MODMA feature names
\texttt{log10\_abs\_beta\_Ch0} and
\texttt{log10\_abs\_beta\_Ch2} correspond
to Fp1 and Fp2, respectively. Fpz
(\texttt{Ch1}) was not included in the
external replication because it was
unavailable in the NEMAR electrode montage.
Although both cohorts used the same beta-band
definition, corresponding electrodes, and
Welch-based power estimation, differences
in sampling frequency, spectral resolution,
segment overlap, and preprocessing prevent
the analysis from being considered an exact
signal-processing replication.
Consequently, the NEMAR experiment was
interpreted as harmonized independent
replication of group-level frontal
beta-power associations, rather than
external validation of the MODMA-trained
classification model.

\begin{table}[t]
\centering
\small
\begin{tabular}{lcc}
\toprule
Characteristic & MODMA & NEMAR \\
\midrule
Participants & 54 & 56 \\
MDD & 26 & 29 \\
Healthy controls & 28 & 27 \\
Frontal electrodes & 3 & 2 \\
Study role & Discovery/ML & Replication \\
\bottomrule
\end{tabular}
\caption{Overview of the two EEG cohorts
used in NeuroMDD.}
\label{tab:datasets}
\end{table}

\subsection{Biomarker Analysis Configuration}
\label{subsec:biomarker_configuration}

The MODMA discovery analysis
\citep{cai2020modma} evaluates
58 participant-level EEG features
derived from the frontal electrodes
Fp1, Fpz, and Fp2.
Feature-level associations with
diagnostic group (MDD versus
healthy controls) are evaluated
using the study's statistical
analysis workflow.
The resulting significance values
are adjusted for multiple testing
using the Benjamini-Hochberg
false discovery rate procedure
\citep{benjamini1995controlling}.
Seven of the 58 evaluated features
survive this correction in the
original unadjusted analysis.
Within-recording temporal stability
is assessed across three
chronological segments of each
MODMA EEG recording: early,
middle, and late.
For each of the 58 EEG features,
segment-level measurements are
obtained by taking the median
across retained 10-second epochs,
with a minimum of 30 retained
epochs per segment.
Temporal agreement is estimated
using the two-way absolute-agreement,
single-measure intraclass correlation
coefficient, ICC(A,1)
\cite{mcgraw1996icc}.
The primary ICC analysis pools
all 54 MODMA participants.
Diagnosis-stratified ICC estimates
are also calculated separately
for the MDD and healthy-control
groups.
Ninety-five percent confidence
intervals for pooled ICC estimates
are obtained using 10,000
participant-level bootstrap
resamples, preserving the three
segment measurements for each
participant.
These analyses characterize
within-recording measurement
consistency rather than
longitudinal test-retest
reliability.
For independent replication,
selected frontal absolute
beta-power associations are
evaluated in the NEMAR cohort
\citep{mumtaz2026nemar}.
Replication is assessed based on
consistency in the direction
of association with the MODMA
discovery findings and statistical
significance after the external
multiple-testing correction.
The replication analysis is
restricted to the selected
Fp1 and Fp2 associations and
does not constitute external
validation of the MODMA-trained
machine-learning classifier.

\subsection{Machine-Learning Configuration}

The primary machine-learning
experiment evaluates whether
the 58-feature MODMA EEG
representation supports
individual-level classification
of major depressive disorder
(MDD) versus healthy controls
(HC).
An L2-regularized logistic
regression classifier is
implemented using the
\texttt{liblinear} solver
and balanced class weights.
Feature standardization is
performed within the
model-training pipeline
to avoid information leakage
between training and
validation partitions.
The regularization parameter
$C$ is selected from the
following predefined grid:

\begin{equation}
C \in \{0.01, 0.1, 1, 10, 100\}.
\end{equation}

Model performance is evaluated
using repeated stratified
nested cross-validation,
consisting of five outer folds
and ten repetitions.
Within each outer training
partition, three-fold
stratified cross-validation
is used for hyperparameter
selection, with balanced
accuracy as the optimization
criterion.
The complete evaluation
configuration is summarized
in Table~\ref{tab:ml_configuration}.

\begin{table}[t]
\centering
\small
\setlength{\tabcolsep}{6pt}
\renewcommand{\arraystretch}{1.15}
\begin{tabular}{ll}
\toprule
Parameter & Configuration \\
\midrule
Classifier & Logistic regression \\
Regularization & L2 \\
Solver & \texttt{liblinear} \\
Class weights & Balanced \\
Input features & All 58 MODMA features \\
Standardization & Within training pipeline \\
Outer CV & 5 folds $\times$ 10 repeats \\
Inner CV & 3 stratified folds \\
Selection metric & Balanced accuracy \\
Permutations & 1,000 \\
Primary metric & Balanced accuracy \\
Secondary metric & ROC AUC \\
\bottomrule
\end{tabular}
\caption{Prespecified primary machine-learning
evaluation configuration for the MODMA
classification experiment.}
\label{tab:ml_configuration}
\end{table}

\subsection{Evaluation Metrics}

The primary classification
performance metric is
balanced accuracy (BA),
defined as

\begin{equation}
\mathrm{BA} =
\frac{
\mathrm{Sensitivity}
+
\mathrm{Specificity}
}{2}.
\end{equation}

Sensitivity represents the
proportion of participants
with MDD correctly classified,
whereas specificity represents
the proportion of healthy
controls correctly classified.
Balanced accuracy assigns
equal importance to the
two diagnostic groups,
reducing dependence on
differences in class
frequencies.
The area under the receiver
operating characteristic
curve (ROC AUC) is reported
as a secondary measure
of discrimination across
classification thresholds.
For each outer cross-validation
repetition, participant-level
out-of-fold predictions are
pooled across the five
outer test folds.
Balanced accuracy is calculated
from the pooled predicted
class labels, whereas ROC AUC
is calculated from the pooled
prediction scores.
The final observed performance
for each metric is the mean
of its ten repetition-level
values.
Statistical significance is
assessed using participant-label
permutation testing, as described
in Experiment 4.
The primary statistical
interpretation is based on
balanced accuracy.
ROC AUC is interpreted as
a secondary outcome and
does not replace the
prespecified primary metric.

\subsection{Permutation Testing}
Statistical significance of
classification performance is
evaluated using 1,000
participant-label permutations.
For each permutation, the complete
nested cross-validation and
hyperparameter-selection procedure
is repeated under shuffled
diagnostic labels.
The empirical one-sided
permutation probability is

\begin{equation}
p =
\frac{1 + N_{\mathrm{null}\geq
\mathrm{observed}}}{1001}.
\end{equation}

The primary hypothesis test
is based on balanced accuracy.
ROC AUC is analyzed as a
secondary outcome.
The permutation procedure
accounts for model-selection
flexibility by repeating
hyperparameter tuning under
the null labels.

\subsection{Reproducibility and Analysis Scope}
The machine-learning evaluation
uses the original frozen analysis
configuration, including the
participant-level feature manifest,
hyperparameter grid, cross-validation
procedure, and permutation plan.
The primary machine-learning evaluation
used random seed 20260929 for the
nested cross-validation procedure
and random seed 20261001 for the
participant-label permutation analysis.
The 1,000-permutation primary
analysis is distinguished from
earlier exploratory analyses
using alternative feature-selection
configurations.
All reported machine-learning
results correspond to the
original all-58-feature
logistic regression experiment.
No independent NEMAR classifier
performance is claimed.


\section{Experiments}
\label{sec:experiments}

We evaluate NeuroMDD through four complementary
experiments designed to distinguish statistical
biomarker discovery, temporal measurement stability,
independent cross-dataset replication, and
individual-level predictive performance.
The experiments use the MODMA and NEMAR cohorts
described in Section~\ref{sec:experimental_setup}.

\subsection{Experiment 1: MODMA Biomarker Discovery}

The first experiment investigates
associations between frontal EEG
features and diagnostic group
(major depressive disorder [MDD]
versus healthy controls [HC])
using the MODMA dataset
\citep{cai2020modma}.
The discovery cohort comprises
54 participants (26 MDD and
28 HC). A total of 58
participant-level EEG features
derived from the frontal
electrodes Fp1, Fpz, and Fp2
are evaluated.
Feature-level statistical
comparisons are performed
between the MDD and HC groups.
To control for multiple
comparisons across the 58
candidate features, the
Benjamini-Hochberg false
discovery rate (BH-FDR)
procedure is applied
\citep{benjamini1995controlling}.
The analysis examines the
direction of group differences
and identifies features
surviving the applied
multiple-testing correction.
Seven of the 58 features
survive BH-FDR correction
in the original unadjusted
discovery analysis.
Among the identified
associations, absolute
beta-band power at Fp1,
Fpz, and Fp2 is higher
in the MDD group than
in healthy controls.
Exploratory sensitivity
analyses additionally
evaluate selected frontal
beta-power associations
after adjustment for age,
gender, and education.
The adjusted associations
at Fp1 and Fp2 are
attenuated and do not
reach nominal statistical
significance (Fp1:
$p=0.0715$; Fp2:
$p=0.0821$).
These results are
interpreted as exploratory
group-level biomarker
associations rather than
evidence of diagnostic
accuracy or causal
relationships.
Detailed discovery
results are presented
in Section~\ref{sec:results}.


\subsection{Experiment 2: Temporal Stability}
\label{subsec:experiment_temporal_stability}

The second experiment evaluates
within-recording temporal stability
of all 58 frontal EEG features
in the MODMA discovery cohort
\citep{cai2020modma}, comprising
54 participants (26 MDD and
28 healthy controls).
Each participant's EEG recording
is divided into three approximately
equal-duration chronological segments:
early, middle, and late.
Within each segment, feature values
are aggregated using the median
across quality-controlled
10-second epochs.
A minimum of 30 retained epochs
is required per segment.
Temporal measurement consistency
is quantified using the two-way
absolute-agreement, single-measure
intraclass correlation coefficient,
ICC(A,1) \cite{mcgraw1996icc}.
The primary analysis pools all
54 participants. Additional
diagnosis-stratified ICC estimates
are calculated separately for
the MDD and healthy-control groups.
Ninety-five percent confidence
intervals for pooled ICC estimates
are calculated using 10,000
participant-level bootstrap
resamples. Resampling is performed
at the participant level while
preserving the three segment
measurements for each participant.
The analysis evaluates the extent
to which EEG feature measurements
remain consistent across segments
within the same recording session.
It does not assess longitudinal
test-retest reliability across
independent recording sessions.
Temporal stability is considered
a measurement property and does
not, by itself, establish diagnostic
validity or predictive utility.
The resulting ICC estimates,
including the frontal beta-power
stability findings, are reported
in Section~\ref{subsec:temporal_stability}.

\subsection{Experiment 3: Independent NEMAR Replication}
\label{subsec:experiment_nemar_replication}

The third experiment investigates
whether selected frontal beta-band
power associations identified in
the MODMA discovery cohort can be
replicated in an independent EEG
dataset.
The external replication analysis
uses the NEMAR dataset
\citep{mumtaz2026nemar},
comprising 56 participants:
29 individuals with major
depressive disorder (MDD)
and 27 healthy controls (HC).
The analysis focuses on absolute
beta-band power measured at the
frontal electrodes Fp1 and Fp2,
which are available in both
datasets. Fpz is not evaluated
because the corresponding
electrode is unavailable in
the NEMAR replication data.
For each selected frontal
beta-power feature, the analysis
evaluates the direction of the
MDD-HC group difference and
its statistical significance
after the external
multiple-testing correction.
Replication is assessed based
on consistency in the direction
of association between the
discovery and replication cohorts,
together with statistical
significance under the external
multiple-testing procedure.
The analysis examines whether
the selected frontal beta-power
associations generalize across
independent participant cohorts.
It does not establish causal
relationships or demonstrate
clinical diagnostic utility.
Importantly, replication is
evaluated at the level of
individual biomarker associations.
No MODMA-trained machine-learning
classifier is evaluated on
the NEMAR cohort; therefore,
this experiment does not
constitute external validation
of classification performance.
The external replication results
are presented in
Section~\ref{sec:results}.

\subsection{Experiment 4: Permutation-Validated
Machine Learning}

The fourth experiment investigates
whether the 58-feature MODMA EEG
representation supports
individual-level discrimination
between participants with major
depressive disorder (MDD) and
healthy controls (HC).
The primary classification model
is L2-regularized logistic regression
with balanced class weights and
the \texttt{liblinear} solver.
Feature standardization is
implemented within the
model-training pipeline to
prevent information leakage
across cross-validation folds.
Model evaluation uses stratified
five-fold outer cross-validation,
repeated ten times.
Within each outer training
partition, three-fold inner
cross-validation is used to
select the regularization
parameter $C$ by maximizing
balanced accuracy.
The candidate values are

\begin{equation}
C \in \{0.01, 0.1, 1, 10, 100\}.
\end{equation}

For each outer cross-validation
repetition, participant-level
out-of-fold predictions are
pooled to calculate balanced
accuracy and the area under
the receiver operating
characteristic curve (ROC AUC).
The primary observed test
statistic is the mean
repeat-level balanced accuracy.
ROC AUC is evaluated as a
secondary performance metric.
To assess whether classification
performance exceeds that
expected under the null
hypothesis of no relationship
between EEG features and
diagnostic labels, 1,000
participant-label permutations
are generated.
For each permutation, the
complete nested cross-validation
procedure, including
hyperparameter selection,
is repeated using the
permuted diagnostic labels.

The empirical permutation
$p$-value is calculated as

\begin{equation}
p =
\frac{
1+\sum_{b=1}^{1000}
\mathbb{I}(T_b \geq T_{\mathrm{obs}})
}{
1001
},
\end{equation}

where $T_{\mathrm{obs}}$
denotes the observed
classification statistic,
$T_b$ denotes the statistic
obtained from permutation $b$,
and $\mathbb{I}(\cdot)$ is
the indicator function.
Balanced accuracy is the
prespecified primary outcome,
whereas ROC AUC is treated
as secondary.
The primary statistical
conclusion is based on the
balanced-accuracy permutation
test rather than substituting
secondary metrics or
exploratory feature-selection
results.
The classification findings
are interpreted as an
assessment of predictive
evidence within the MODMA
cohort and do not constitute
external validation on
the NEMAR dataset.
The observed performance
metrics and permutation-test
results are reported in
Section~\ref{sec:results}.

\subsection{Experimental Interpretation}

The four experiments provide
different forms of scientific
evidence.
Experiment 1 identifies
statistical associations
between EEG features and MDD.
Experiment 2 evaluates
measurement consistency
across recording segments.
Experiment 3 assesses
whether selected associations
replicate in an independent cohort.
Experiment 4 evaluates
whether multivariate EEG
features provide individual-level
predictive performance exceeding
a permutation-based null
distribution.
These outcomes are interpreted
separately because significant
biomarker associations and
external association replication
do not establish clinically
reliable diagnostic classification.


\section{Results and Analysis}
\label{sec:results}

This section reports the results of four
NeuroMDD experiments: statistical biomarker
discovery, within-recording temporal stability
assessment, independent cross-dataset
replication, and permutation-validated
classification.
Demographic and clinical characteristics,
together with exploratory covariate-adjusted
sensitivity analyses, are also presented.

\subsection{Demographic and Clinical Characteristics}
The MODMA discovery cohort comprised 54 participants,
including 26 individuals with major depressive disorder
(MDD) and 28 healthy controls (HC).
No statistically significant differences were observed
between groups in age (MDD: $30.69 \pm 10.85$ years;
HC: $30.64 \pm 8.52$ years; $p=0.8217$) or gender
distribution (MDD: 11 female and 15 male;
HC: 10 female and 18 male; $p=0.8280$).
However, participants with MDD had significantly
fewer years of education than healthy controls
($13.35 \pm 3.57$ versus $16.68 \pm 1.93$ years;
$p=0.00016$).
Significant between-group differences were also
observed in depression severity (PHQ-9),
childhood trauma (CTQ-SF), life events (LES),
social support (SSRS), anxiety symptoms (GAD-7),
and sleep quality (PSQI), with all nominal
$p$-values below 0.001.
Table~\ref{tab:demographics} summarizes the
demographic and clinical characteristics
of the MODMA discovery cohort.

\begin{table}[t]
\centering
\caption{Demographic and clinical characteristics
of the MODMA discovery cohort.}
\label{tab:demographics}
\small
\resizebox{\columnwidth}{!}{
\begin{tabular}{lccc}
\toprule
Variable & MDD ($n=26$) & HC ($n=28$) & $p$-value \\
\midrule
Age (years) & $30.69 \pm 10.85$ & $30.64 \pm 8.52$ & 0.82174 \\
Education (years) & $13.35 \pm 3.57$ & $16.68 \pm 1.93$ & 0.00016 \\
PHQ-9 & $17.77 \pm 4.88$ & $2.32 \pm 1.93$ & $<0.00001$ \\
CTQ-SF & $50.23 \pm 11.97$ & $41.32 \pm 7.26$ & 0.00065 \\
LES & $-46.42 \pm 63.04$ & $0.71 \pm 13.47$ & 0.00015 \\
SSRS & $32.92 \pm 8.74$ & $42.14 \pm 6.39$ & 0.00019 \\
GAD-7 & $13.04 \pm 5.40$ & $1.54 \pm 1.88$ & $<0.00001$ \\
PSQI & $12.00 \pm 5.21$ & $3.32 \pm 2.18$ & $<0.00001$ \\
\midrule
Female / Male & 11 / 15 & 10 / 18 & 0.82800 \\
\bottomrule
\end{tabular}
}
\vspace{2pt}

\footnotesize
Values are mean $\pm$ standard deviation unless
otherwise indicated. Continuous variables were
compared using two-sided Mann-Whitney U tests;
gender distribution was compared using a
chi-square test. Reported $p$-values are nominal
and have not been adjusted for multiple comparisons.
\end{table}

\paragraph{Potential Confounding.}

Although age and gender distributions were similar
between diagnostic groups, significant differences
in education and clinical characteristics may
influence the observed frontal EEG associations.
Medication status was not available in the
recovered participant-level analysis records.
Consequently, medication-related confounding
could not be assessed.
The demographic and clinical comparisons
reported above are descriptive and do not
establish that the EEG biomarker associations
are independent of these covariates.

\paragraph{Covariate-Adjusted Beta-Power Sensitivity Analysis.}

To assess potential demographic confounding,
exploratory ordinary least-squares regression
models were fitted separately for frontal
beta-power features at Fp1 and Fp2.
The dependent variables were participant-level
log10-transformed absolute beta-power measurements.
Diagnostic group (MDD versus HC) was the primary
predictor. Adjusted models included age, gender,
and years of education as covariates.
Heteroskedasticity-consistent HC3 standard errors
were used to calculate confidence intervals
and statistical significance.
In unadjusted analyses, MDD status was associated
with higher beta power at Fp1
($\beta=0.2009$, 95\% CI [0.0847, 0.3170],
$p=0.0007$) and Fp2
($\beta=0.1973$, 95\% CI [0.0794, 0.3152],
$p=0.0010$).
After adjustment for age, gender, and education,
the associations remained positive but did not
reach the conventional 0.05 significance threshold.
At Fp1, the adjusted coefficient was
$\beta=0.1407$ (95\% CI [-0.0123, 0.2937],
$p=0.0715$). At Fp2, the adjusted coefficient
was $\beta=0.1454$
(95\% CI [-0.0185, 0.3093], $p=0.0821$).
These findings indicate that the unadjusted
frontal beta-power associations were attenuated
following demographic adjustment. Although
the direction of association was preserved,
the adjusted estimates were statistically
uncertain. Therefore, the findings should
not be interpreted as establishing
demographically independent EEG biomarkers
of MDD.
Medication status was unavailable in the
recovered analysis records and could not
be incorporated into the regression models.
Residual confounding by medication exposure
and other clinical characteristics remains
possible.

\begin{table}[t]
\centering
\caption{Exploratory demographic-adjusted
sensitivity analysis of frontal beta power
in the MODMA discovery cohort ($N=54$).}
\label{tab:beta_covariate_sensitivity}
\small
\resizebox{\columnwidth}{!}{
\begin{tabular}{llccc}
\toprule
Electrode & Model & $\beta_{\mathrm{MDD}}$
& 95\% CI & $p$-value \\
\midrule
Fp1 & Unadjusted & 0.2009
& [0.0847, 0.3170] & 0.0007 \\
Fp1 & Adjusted & 0.1407
& [-0.0123, 0.2937] & 0.0715 \\
Fp2 & Unadjusted & 0.1973
& [0.0794, 0.3152] & 0.0010 \\
Fp2 & Adjusted & 0.1454
& [-0.0185, 0.3093] & 0.0821 \\
\bottomrule
\end{tabular}
}
\vspace{2pt}

\footnotesize
Adjusted models included age, gender, and
years of education. Confidence intervals
and $p$-values were calculated using HC3
heteroskedasticity-consistent standard errors.
All tests were exploratory and two-sided;
$p$-values were not corrected for multiple
comparisons.
\end{table}

\subsection{MODMA Biomarker Discovery}

Seven of the 58 frontal EEG features
evaluated in the MODMA cohort survived
Benjamini-Hochberg false discovery rate
correction in the original unadjusted
analysis.
Among the identified associations,
absolute beta-band power was higher
in participants with major depressive
disorder (MDD) than in healthy controls
at Fp1, Fpz, and Fp2.
Exploratory regression analyses
further examined the associations
at Fp1 and Fp2 before and after
adjustment for age, gender,
and years of education.
In the unadjusted models,
MDD status was associated with
higher absolute beta power at
Fp1 ($\beta=0.2009$, $p=0.0007$)
and Fp2 ($\beta=0.1973$,
$p=0.0010$).
After demographic adjustment,
the estimated associations
remained positive but no longer
reached nominal statistical
significance.
At Fp1, the adjusted estimate
was $\beta=0.1407$
(95\% CI $[-0.0123, 0.2937]$;
$p=0.0715$).
At Fp2, the adjusted estimate
was $\beta=0.1454$
(95\% CI $[-0.0185, 0.3093]$;
$p=0.0821$).
These findings indicate that
the statistical evidence for
the selected frontal beta-power
associations was attenuated
following demographic adjustment,
although the direction of the
estimated associations was
preserved.
Medication exposure information
was unavailable, preventing
additional adjustment for this
potential confounder.
Accordingly, the findings
should be interpreted as
exploratory group-level
associations rather than
evidence of demographically
independent biomarkers or
validated individual-level
diagnostic performance.
Table~\ref{tab:modma_results}
summarizes the original
discovery findings, while
Table~\ref{tab:beta_covariate_sensitivity}
presents the exploratory
covariate-adjusted results.

\begin{table}[t]
\centering
\small
\setlength{\tabcolsep}{5pt}
\renewcommand{\arraystretch}{1.15}

\begin{tabular}{lc}
\toprule
MODMA Result & Value \\
\midrule
Participants & 54 \\
MDD / healthy controls & 26 / 28 \\
Frontal electrodes & Fp1, Fpz, Fp2 \\
Features evaluated & 58 \\
BH-FDR significant features & 7 \\
Frontal beta-power direction & Higher in MDD \\
\bottomrule
\end{tabular}
\caption{Summary of EEG biomarker discovery
in the MODMA cohort ($N=54$; 26 MDD and
28 healthy controls). Seven of the 58
evaluated EEG features survived
Benjamini-Hochberg false discovery
rate correction in the original
unadjusted analysis, including
elevated absolute beta-band power
at Fp1, Fpz, and Fp2 in participants
with MDD. Exploratory adjustment
for age, gender, and education
attenuated the Fp1 and Fp2
associations, which no longer
reached nominal statistical
significance.}
\label{tab:modma_results}
\end{table}


\subsection{Temporal Stability Results}
\label{subsec:temporal_stability}
The within-recording temporal stability
analysis demonstrated good agreement
for frontal absolute beta-band power
across all three evaluated electrodes.

\paragraph{Verification of ICC Estimates.}
Independent recalculation confirmed
all 58 ICC(A,1) point estimates
from the original statistical analysis.
The recalculated estimates agreed
with the frozen results within
a tolerance of $10^{-6}$,
with a maximum absolute difference
of $1.78 \times 10^{-15}$.
The 95\% bootstrap confidence
intervals for frontal beta power
at Fp1, Fpz, and Fp2 were also
independently reproduced using
the original random seed.
All six confidence limits matched
the original results to six
decimal places.

\paragraph{Frontal Beta-Power Stability.}
The pooled ICC(A,1) estimates
were 0.8261 at Fp1
(95\% CI [0.7464, 0.9121]),
0.8369 at Fpz
(95\% CI [0.7573, 0.9229]),
and 0.8412 at Fp2
(95\% CI [0.7569, 0.9272]).
Diagnosis-stratified estimates
also indicated good
within-recording agreement
in both the MDD and
healthy-control groups.
Table~\ref{tab:verified_stability}
presents the pooled and
diagnosis-stratified ICC estimates.

\begin{table}[t]
\centering
\caption{Within-recording temporal stability
of frontal absolute beta power in MODMA.}
\label{tab:verified_stability}
\small
\resizebox{\columnwidth}{!}{
\begin{tabular}{lcccc}
\toprule
Electrode & Pooled ICC(A,1) & 95\% CI
& HC ICC & MDD ICC \\
\midrule
Fp1 & 0.8261 & [0.7464, 0.9121]
& 0.8037 & 0.7907 \\
Fpz & 0.8369 & [0.7573, 0.9229]
& 0.8040 & 0.8068 \\
Fp2 & 0.8412 & [0.7569, 0.9272]
& 0.8317 & 0.8050 \\
\bottomrule
\end{tabular}
}
\vspace{2pt}
\footnotesize
Pooled ICC(A,1) estimates were calculated
using 54 participants. Confidence intervals
were obtained from 10,000 participant-level
bootstrap resamples. HC and MDD columns
show diagnosis-stratified point estimates.
\end{table}

\paragraph{Interpretation and Limitations.}
These findings support the
within-recording consistency
of frontal absolute beta-power
measurements.
However, the analysis evaluated
segments from the same recording
session and therefore does not
establish longitudinal test-retest
reliability across independent
recording sessions.
Furthermore, temporal stability
does not independently demonstrate
diagnostic validity or establish
that the observed EEG associations
are unaffected by demographic
or clinical confounding.


\subsection{Independent NEMAR Replication}
\label{subsec:nemar_replication}

The independent NEMAR analysis
confirmed the direction of the
selected frontal beta-power
associations identified in MODMA.
Absolute beta-band power at
both Fp1 and Fp2 was higher
in participants with major
depressive disorder (MDD)
than in healthy controls (HC).
Both associations survived
the multiple-testing correction
applied to the independent
replication analysis.
Table~\ref{tab:nemar_results}
summarizes the association-level
replication findings.

\begin{table}[t]
\centering
\small
\begin{tabular}{lcc}
\toprule
Electrode & Direction & FDR Result \\
\midrule
Fp1 & Higher in MDD & Significant \\
Fp2 & Higher in MDD & Significant \\
\bottomrule
\end{tabular}

\caption{Independent association-level
replication of selected frontal
beta-power biomarkers in NEMAR
($N=56$; 29 MDD, 27 HC).
Both associations reproduced the
MODMA direction and survived
multiple-testing correction.
Exact effect estimates and adjusted
$p$-values are not reported here.}
\label{tab:nemar_results}
\end{table}
These findings provide evidence
of cross-dataset reproducibility
for the selected frontal beta-power
associations.
However, this evidence is limited
to the two evaluated electrodes
and does not establish replication
of the complete 58-feature
MODMA biomarker profile.
The replication results represent
group-level statistical associations,
not individual-level predictive
validation. No MODMA-trained
classifier was evaluated on NEMAR;
therefore, these findings do not
establish externally validated
diagnostic performance.

\subsection{Permutation-Validated Classification}
The primary classification analysis
yielded a mean balanced accuracy
of 0.5820 and a secondary mean
ROC AUC of 0.6272.
The permutation null distributions
had mean values of 0.4926 for
balanced accuracy and 0.4907
for ROC AUC, with standard
deviations of 0.0667 and
0.0818, respectively.
\paragraph{Primary Classification Result.}
For balanced accuracy,
94 of the 1,000 permutation
statistics equaled or exceeded
the observed performance,
yielding an empirical
one-sided $p$-value of
\begin{equation}
p_{\mathrm{BA}} =
\frac{94+1}{1000+1}
= 0.0949.
\end{equation}
This result did not reach
the conventional significance
threshold of $p<0.05$.
Therefore, the primary
analysis did not provide
sufficient evidence to reject
the permutation null hypothesis.
\paragraph{Secondary Classification Result.}
For ROC AUC,
48 of the 1,000 permutation
statistics equaled or exceeded
the observed performance,
yielding
\begin{equation}
p_{\mathrm{AUC}} =
\frac{48+1}{1000+1}
= 0.0490.
\end{equation}
Although the secondary ROC AUC
result reached nominal
statistical significance,
it does not overturn the
nonsignificant primary
balanced-accuracy result.
Table~\ref{tab:ml_results}
summarizes the observed
classification performance
and permutation statistics.

\begin{table}[t]
\centering
\small
\begin{tabular}{lcc}
\toprule
Metric & Balanced Acc. & ROC AUC \\
\midrule
Observed mean & 0.5820 & 0.6272 \\
Null mean & 0.4926 & 0.4907 \\
Null SD & 0.0667 & 0.0818 \\
Null $\geq$ observed & 94 & 48 \\
Permutations & 1,000 & 1,000 \\
Empirical $p$-value & 0.0949 & 0.0490 \\
\bottomrule
\end{tabular}
\caption{Classification performance
and permutation-test results for
the prespecified all-58-feature
logistic regression model.
Balanced accuracy is the primary
outcome; ROC AUC is secondary.}
\label{tab:ml_results}
\end{table}

\paragraph{Interpretation.}
The classification findings
indicate that the observed
primary balanced accuracy
was not statistically
distinguishable from the
permutation null distribution
at the prespecified
significance threshold.
Consequently, the present
results do not establish
reliable individual-level
MDD classification.
Independent external
classifier validation
remains necessary.


\subsection{Exploratory Model Explainability}
\label{sec:shap_exploratory}

To investigate feature-level contributions to the
fitted classification model, we conducted an
exploratory analysis using SHapley Additive
exPlanations (SHAP).
The analysis included all 58 EEG features
from 54 MODMA participants (26 MDD and
28 healthy controls). Features were standardized
using \texttt{StandardScaler}, and an
L2-regularized logistic regression model was
fitted using balanced class weights, the
\texttt{liblinear} solver, and $C=1.0$.
SHAP values were calculated using
\texttt{LinearExplainer}. Unlike the primary
classification experiment, this model was
fitted to the complete dataset without nested
cross-validation. The resulting explanations
therefore describe in-sample model behavior
rather than independently validated predictions.
\subsubsection{SHAP Contribution Distribution}
\begin{figure}[!t]
    \centering

    \includegraphics[
        width=\linewidth,
        height=0.72\textheight,
        keepaspectratio
    ]{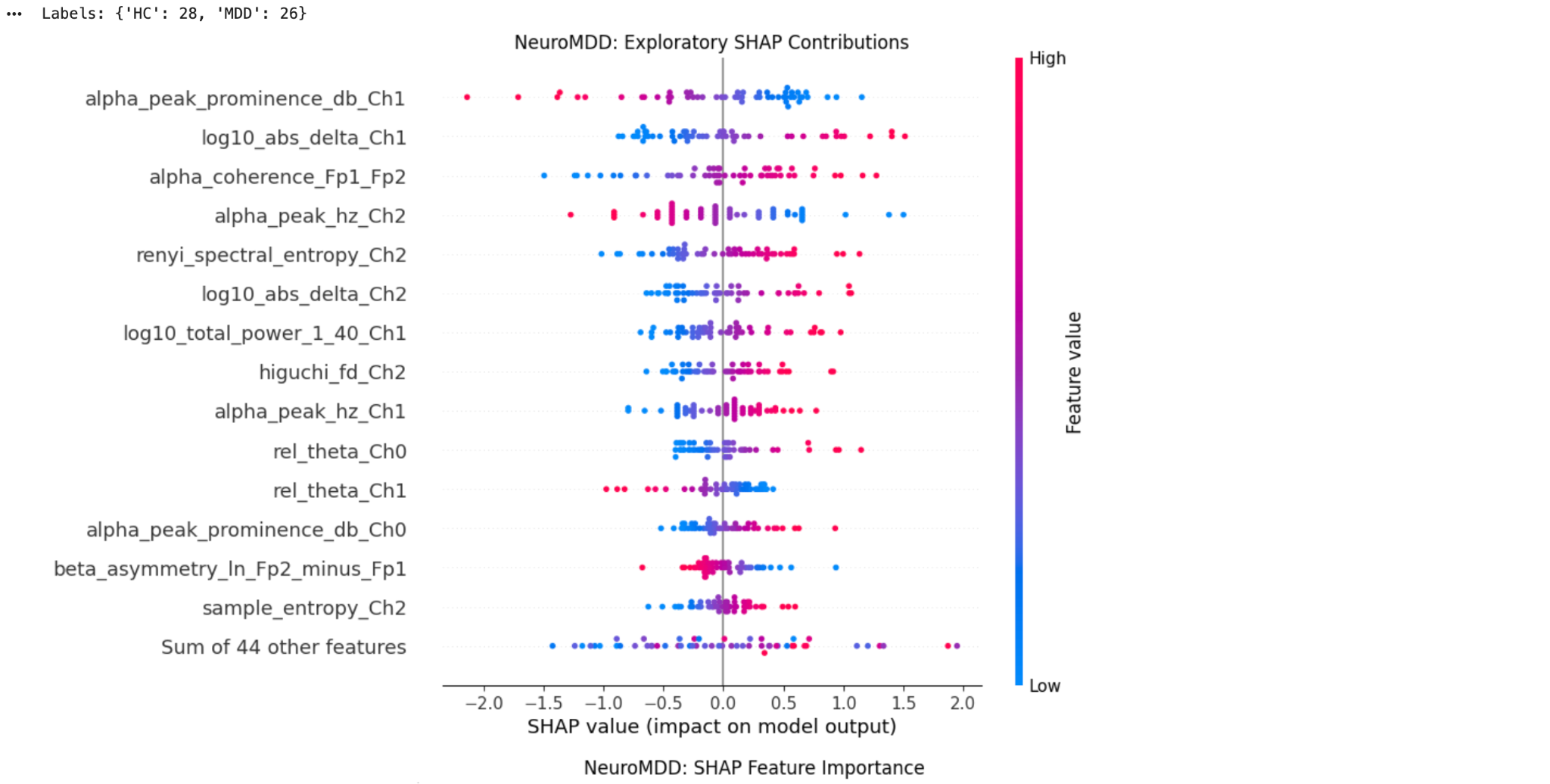}
\caption{Exploratory SHAP beeswarm plot
    illustrating the distribution and direction
    of feature contributions across 54 MODMA
    participants. Each point represents a
    participant-level SHAP value for an EEG
    feature. These explanations describe
    in-sample model behavior and do not
    constitute independent predictive
    validation.}
 \label{fig:shap_beeswarm}
\end{figure}

Figure~\ref{fig:shap_beeswarm} visualizes
the distribution of feature-level SHAP
contributions across MODMA participants.
Positive SHAP values indicate contributions
toward the MDD class, while negative values
indicate contributions toward the
healthy-control class, assuming MDD is
encoded as the positive model class.


\begin{figure}[!t]
    \centering

    \includegraphics[
        width=\linewidth,
        height=0.72\textheight,
        keepaspectratio
    ]{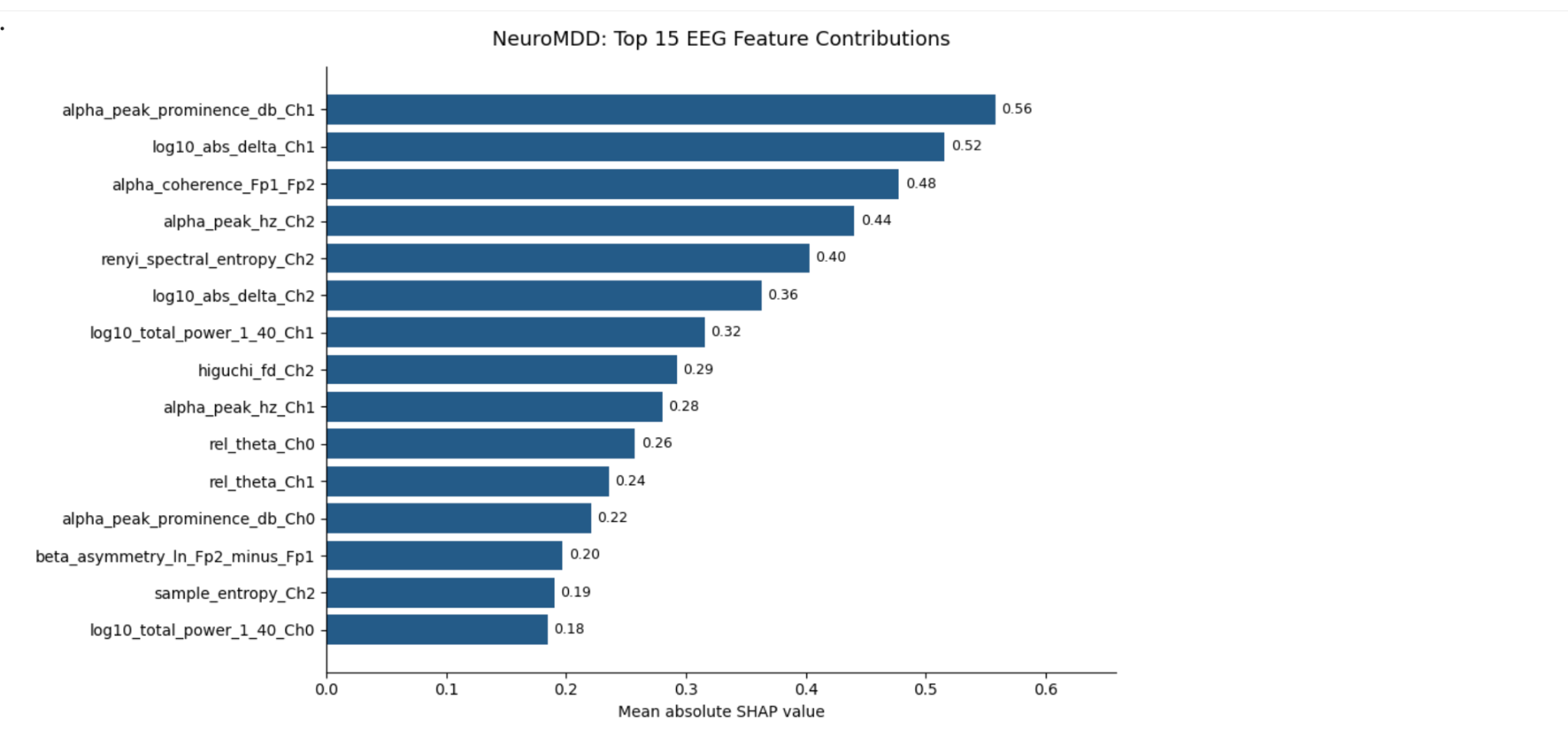}

    \caption{Exploratory SHAP feature-importance
    bar chart for the full-data MODMA logistic
    regression model. Mean absolute SHAP values
    summarize the magnitude of feature
    contributions to in-sample predictions.
    These results do not establish independent
    predictive validation.}

    \label{fig:shap_importance}
\end{figure}
\subsubsection{SHAP Feature Importance}
Mean absolute SHAP values were used to
summarize the magnitude of individual
feature contributions.
The highest-ranked features included
alpha peak prominence at Ch1,
log-transformed absolute delta power
at Ch1, and alpha coherence between
Fp1 and Fp2.

\subsubsection{Top 15 EEG Feature Contributions}
\begin{figure}[!t]
    \centering

    \includegraphics[
        width=\linewidth,
        height=0.72\textheight,
        keepaspectratio
    ]{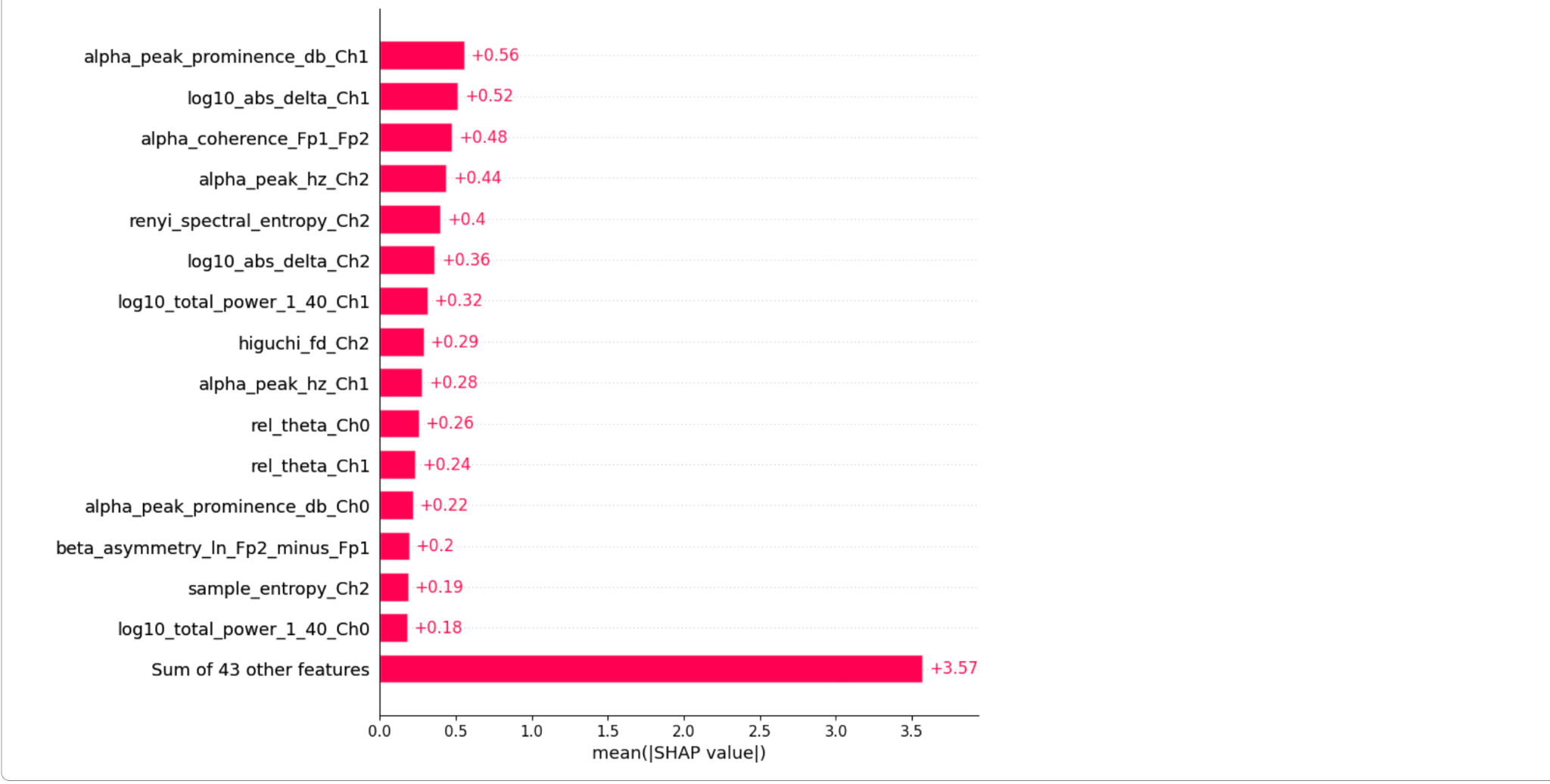}

    \caption{Top 15 EEG feature contributions
    in the exploratory full-data logistic
    regression model. Features are ranked
    by mean absolute SHAP value across
    54 MODMA participants. These rankings
    characterize in-sample model behavior
    and do not establish independent
    predictive validation.}

    \label{fig:shap_top15}
\end{figure}

Figure~\ref{fig:shap_top15} highlights
the 15 EEG features with the largest
individual mean absolute SHAP values.
Alpha peak prominence at Ch1 (0.56),
log-transformed absolute delta power
at Ch1 (0.52), and alpha coherence
between Fp1 and Fp2 (0.48) showed
the largest contributions.
Other highly ranked measurements included
alpha peak frequency at Ch2 (0.44)
and Renyi spectral entropy at Ch2 (0.40).

\subsubsection{Interpretation and Limitations}

The exploratory SHAP results identify
features that contribute to the fitted
model's predictions. They should not
be equated with the seven biomarkers
that survived false discovery rate
correction in the MODMA statistical
discovery analysis.

Moreover, correlated EEG measurements
may influence the attribution assigned
to individual features.
The primary classifier achieved mean
balanced accuracy of 0.5820 with an
empirical permutation $p$-value of
0.0949, which did not reach statistical
significance.
Accordingly, the SHAP findings provide
descriptive model interpretation only
and do not establish diagnostic validity
or change the primary experimental
conclusions.


\subsection{Summary of Findings}
\label{sec:summary_findings}

The NeuroMDD experiments revealed
distinct levels of evidence for
frontal EEG biomarkers associated
with major depressive disorder.
The MODMA discovery analysis
identified seven EEG features
surviving false discovery rate
correction in the unadjusted
analysis, including elevated
frontal absolute beta-band power.
However, the selected Fp1 and Fp2
associations did not retain
nominal statistical significance
following demographic adjustment.
Independent NEMAR replication
supported the reproducibility
of selected frontal beta-power
associations at Fp1 and Fp2.
The temporal stability analysis
additionally demonstrated
within-recording consistency
of frontal beta-power measurements.
In contrast, the primary
classification analysis did not
achieve statistical significance
under permutation testing
(balanced accuracy = 0.5820;
$p=0.0949$).
The secondary ROC AUC result
was nominally significant
(AUC = 0.6272; $p=0.0490$),
but did not alter the
primary conclusion.
Exploratory SHAP analysis
provided descriptive information
about feature contributions
within the fitted model,
without establishing
predictive generalizability.
Collectively, these findings
suggest that selected frontal
EEG associations may be
reproducible and temporally
consistent within a recording,
while remaining insufficient
to establish reliable
individual-level MDD
classification.
The results therefore support
further biomarker investigation
and independent predictive
validation rather than
immediate diagnostic application.


\section{Discussion}

The NeuroMDD findings highlight
the importance of distinguishing
statistical biomarker associations,
measurement reliability,
cross-dataset reproducibility,
and individual-level predictive
performance when evaluating
frontal EEG biomarkers for
major depressive disorder (MDD).
\paragraph{Interpretation of Frontal EEG Associations.}
The identification of elevated
frontal absolute beta-band power
suggests that beta-frequency
activity warrants further
investigation as a potential
electrophysiological correlate
of MDD.
The independent replication of
selected Fp1 and Fp2 associations
provides additional support
for their reproducibility
across distinct datasets.
However, the attenuation of
these associations following
adjustment for demographic
variables indicates that
their statistical evidence
may be sensitive to
participant characteristics.
Consequently, the observed
associations should be
considered exploratory
rather than established
demographically independent
biomarkers.
\paragraph{Measurement Stability and Reproducibility.}
The temporal stability findings
suggest that frontal absolute
beta-power measurements exhibit
consistent values across
segments of the same
EEG recording.
This consistency is relevant
to biomarker evaluation because
unstable measurements may
complicate the interpretation
of group-level differences.
Nevertheless, within-recording
agreement does not establish
longitudinal reliability
across separate sessions.
Similarly, independent
association-level replication
strengthens confidence in
selected group differences
but does not demonstrate
that the same measurements
can accurately classify
previously unseen individuals.
\paragraph{Implications for Diagnostic Prediction.}
The contrast between the
biomarker-discovery findings
and the nonsignificant
primary classification result
illustrates a central
challenge in EEG-based
MDD research.
A feature may exhibit
a statistically detectable
difference between diagnostic
groups without providing
sufficient separation for
reliable individual-level
prediction.
The nominally significant
secondary ROC AUC result
does not resolve this
limitation, particularly
given the nonsignificant
prespecified primary
balanced-accuracy test.
Accordingly, the present
classification results
do not support clinical
diagnostic deployment.
\paragraph{Methodological Implications and Future Research.}
The findings emphasize the
value of evaluating candidate
EEG biomarkers through
complementary analyses
rather than relying
exclusively on statistical
significance or
classification performance.
Future investigations should
include larger and more
diverse cohorts, improved
control of demographic
and clinical confounders,
and standardized recording
and preprocessing procedures.
Longitudinal recordings
would help determine whether
frontal beta-power stability
extends beyond a single
recording session.
Most importantly, independent
external evaluation of
trained classification models
is required to determine
whether the observed
biomarker associations
generalize to unseen
participants and datasets.
Overall, NeuroMDD provides
a framework for evaluating
distinct dimensions of
EEG biomarker evidence
while demonstrating that
reproducible group-level
associations alone are
insufficient to establish
diagnostic utility.


\section{Limitations}
\begin{enumerate}

\item \textbf{Small sample sizes and limited statistical power.}
The primary MODMA analysis includes only 54 participants
(26 MDD and 28 healthy controls), while the independent
NEMAR replication cohort includes 56 participants
(29 MDD and 27 healthy controls). Although seven
MODMA biomarkers survive false discovery rate correction,
these relatively small cohorts limit statistical precision,
the reliability of estimated effects, and generalizability
to broader clinical populations. The findings should be
interpreted as preliminary biomarker evidence rather
than population-level estimates.

\item \textbf{Restricted frontal electrode coverage.}
The MODMA analysis uses three frontal EEG electrodes
(Fp1, Fpz, and Fp2), rather than whole-scalp recordings.
This limits the investigation of spatially distributed
neural activity, interregional connectivity, and
potential biomarkers outside frontal regions.
Consequently, the reported associations do not
establish that frontal beta power is the strongest
or most informative EEG biomarker of MDD.

\item \textbf{Partial cross-dataset replication.}
Independent replication in NEMAR focuses on selected
frontal beta-power associations at Fp1 and Fp2,
rather than all 58 MODMA features. The Fpz association
could not be evaluated because the corresponding
electrode was unavailable in the replication data.
Although both evaluated associations reproduce their
direction and survive multiple-testing correction,
differences in recording conditions, participant
characteristics, and preprocessing may influence
cross-dataset comparability. These results establish
replication of selected associations, not the complete
MODMA biomarker profile.

\item \textbf{Nonsignificant primary classification result.}
The all-58-feature logistic regression model achieves
mean balanced accuracy of 58.2\% under repeated
nested cross-validation, but its empirical
permutation test is not statistically significant
($p=0.0949$). Although secondary ROC AUC reaches
0.6272 with a nominal $p=0.0490$, this secondary
finding does not overturn the primary result.
The study therefore does not establish reliable
individual-level MDD classification. Furthermore,
no MODMA-trained classifier was externally evaluated
on NEMAR, leaving out-of-dataset predictive
generalization untested.

\end{enumerate}


\section{Data and Code Availability}
\label{subsec:data_code_availability}
\noindent\textbf{Data Availability:}
This study used two previously published
EEG datasets: the Multi-modal Open Dataset
for Mental-disorder Analysis (MODMA)
\cite{cai2020modma} and the NEMAR dataset
nm000114, version 1.0.0
\cite{mumtaz2026nemar}.
The MODMA discovery analysis included
54 participants (26 MDD and 28 healthy
controls), while the independent NEMAR
replication analysis included 56
participants (29 MDD and 27 healthy
controls).
Both datasets are maintained by their
respective providers. Access to the
original EEG recordings is subject
to the conditions and data-use
requirements established by
those providers.
\medskip

\noindent\textbf{Code Availability:}
The NeuroMDD analyses were implemented
using Python-based computational workflows
for EEG preprocessing, feature extraction,
statistical biomarker discovery,
within-recording temporal stability
assessment, cross-dataset association
replication, and machine-learning
evaluation.
The computational evaluation included
nested cross-validation,
participant-label permutation testing,
and exploratory SHAP-based
model interpretation.
Analysis scripts, derived statistical
results, and reproducibility materials
were maintained as part of the
NeuroMDD research workflow.
A public repository or external
distribution mechanism for these
materials has not been specified
in the present manuscript.


\section{Ethics and Dataset Use}
\label{subsec:ethics_dataset_use}

This study was conducted as a secondary
analysis of previously collected EEG
recordings from two independent
research datasets: the Multi-modal
Open Dataset for Mental-disorder
Analysis (MODMA) \cite{cai2020modma}
and NEMAR dataset nm000114,
version 1.0.0 \cite{mumtaz2026nemar}.
No new participants were recruited,
and no additional EEG recordings,
clinical interviews, or diagnostic
assessments were collected
specifically for this investigation.
The analyses were performed using
existing research data, with dataset
access, processing, and reporting
subject to the applicable conditions
and usage requirements established
by the original data providers.
The study evaluated group-level
EEG biomarker associations,
within-recording temporal stability,
independent cross-dataset
association-level replication,
and exploratory individual-level
machine-learning classification.
The independent NEMAR analysis
was limited to selected frontal
beta-power associations and did
not constitute external validation
of the MODMA-trained classifier.
All findings are intended for
research interpretation only.
The NeuroMDD framework has not
been established as a clinically
validated diagnostic system,
and its outputs should not be
used to make individual clinical
diagnoses or treatment decisions.


\section{Study Contributions and Novelty}
\label{subsec:study_contributions}
Previous EEG-based investigations
have explored spectral biomarkers,
frontal asymmetry, nonlinear
signal characteristics, and
machine-learning approaches
for identifying major
depressive disorder (MDD)
\cite{mumtaz2017eeg, 
acharya2018depression,shi2020depression}.
Building on this literature,
NeuroMDD contributes an integrated,
reproducibility-oriented framework
for evaluating frontal EEG
biomarker evidence.
The study does not propose
a novel EEG feature or
classification algorithm.
Instead, its distinguishing
contribution is the systematic
evaluation of complementary
dimensions of biomarker
evidence within a common
analytical framework.
The principal contributions
are summarized below.

\begin{enumerate}
\item \textbf{Statistically controlled
biomarker discovery.}
NeuroMDD combines frontal EEG
feature analysis with
false discovery rate correction
to identify candidate
group-level associations.
Exploratory demographic-adjustment
analyses additionally examine
the sensitivity of selected
associations to potential
confounding.

\item \textbf{Within-recording
measurement stability.}
The framework evaluates
the consistency of EEG
measurements across
chronological segments
of individual recordings.
Intraclass correlation
analysis provides a
measurement-level assessment
that is distinct from
statistical group differences
and diagnostic prediction.

\item \textbf{Independent
association-level replication.}
Selected frontal beta-power
associations are examined
in an independent dataset
to assess cross-dataset
reproducibility.
This component distinguishes
replication of group-level
associations from external
validation of a trained
diagnostic classifier.

\item \textbf{Permutation-validated
predictive evaluation.}
The framework evaluates
individual-level classification
using repeated nested
cross-validation and
participant-label
permutation testing.
This approach examines
whether observed predictive
performance exceeds that
expected under the
permutation null hypothesis,
rather than relying
exclusively on apparent
classification accuracy.

\end{enumerate}
The central contribution
of NeuroMDD is therefore
the explicit separation
of four forms of evidence:
statistical association,
within-recording stability,
independent association
replication, and
individual-level prediction.
By examining these
dimensions together,
the framework supports
a more cautious and
transparent interpretation
of candidate EEG biomarkers.
This distinction is
particularly important
because reproducible
group-level associations
and stable EEG measurements
do not necessarily establish
reliable diagnostic
classification.
NeuroMDD thus provides
an integrated evaluation
strategy for investigating
frontal EEG biomarkers
while identifying the
additional validation
required before potential
clinical application.


\section{Conclusion}
\label{subsec:conclusion_contributions}
NeuroMDD investigated frontal EEG
biomarkers for major depressive
disorder (MDD) through an integrated
evaluation of statistical association,
within-recording measurement stability,
independent replication, and
individual-level predictive performance.
The findings identified frontal
beta-power associations that survived
multiple-testing correction in the
MODMA discovery analysis, with
selected associations independently
replicated in NEMAR.
However, the statistical evidence
for the selected Fp1 and Fp2
associations weakened following
demographic adjustment, and the
primary classification analysis
did not demonstrate statistically
significant predictive performance.
These results highlight an
important distinction:
reproducible group-level
EEG associations and stable
within-recording measurements
do not necessarily translate
into reliable individual-level
diagnostic classification.
The principal contribution
of NeuroMDD is the integration
of complementary biomarker
evaluation strategies within
a reproducibility-oriented
research framework.
By distinguishing association,
measurement consistency,
independent replication, and
predictive validity, the study
provides a structured basis
for interpreting candidate
EEG biomarkers without
overstating their
clinical applicability.
Future investigations should
prioritize larger and more
diverse cohorts, longitudinal
reliability assessment,
improved control of
demographic and clinical
confounders, and independent
external validation of
trained classification models.
Overall, NeuroMDD supports
continued investigation of
frontal EEG biomarkers
while emphasizing that
additional validation is
necessary before
diagnostic application.


\subsection{Future Work}
\label{subsec:future_work}

Future NeuroMDD research should
extend the present findings
through four complementary
directions aimed at improving
biomarker reproducibility,
predictive generalization,
and clinical relevance.
\begin{enumerate}
\item \textbf{Larger and more
representative cohorts.}
Future studies should incorporate
larger, independently collected
EEG datasets with greater
demographic and clinical diversity.
These cohorts would enable
more precise effect estimation,
improved statistical power,
and more comprehensive
assessment of potential
confounding factors,
including medication exposure.

\item \textbf{Expanded EEG coverage
and multimodal measurements.}
Whole-scalp EEG recordings
should be investigated
alongside functional
connectivity measures,
time-frequency features,
and complementary clinical
information.
Comparative analyses could
determine whether these
additional measurements
improve reproducibility
or predictive performance
beyond the frontal EEG
features examined in NeuroMDD.

\item \textbf{Independent external
classifier validation.}
Future work should harmonize
EEG preprocessing and
feature extraction across
independent datasets.
Classification models
developed in one cohort
should then be evaluated
on previously unseen
external participants
using prespecified
performance metrics,
confidence intervals,
calibration measures,
and appropriate
statistical testing.
This would directly assess
predictive generalization,
which remains unestablished
by the present
association-level replication.

\item \textbf{Longitudinal reliability
and treatment-response studies.}
Repeated EEG recordings
across separate sessions
should be used to evaluate
longitudinal test-retest
reliability.
Prospective investigations
could also examine
relationships between
frontal EEG biomarkers,
symptom severity,
treatment-related changes,
and subsequent clinical
outcomes.
These studies would help
determine whether candidate
EEG measurements have
potential value beyond
cross-sectional diagnostic
group comparisons.

\end{enumerate}
Together, these directions
provide a pathway toward
more rigorous evaluation
of frontal EEG biomarkers,
with particular emphasis
on external predictive
validation and longitudinal
reproducibility.


\end{document}